# In-Space Servicer Reinforcement Learning Locomanipulation: Simulation Training and Ground Testing

*Samantha Chapin[*], Anthony Iannuzzi, Roxana Leontie, Matthew D. Brunner, Katherine McBryan, Bryan Pat Hoskins, Alexander Wang, Noah Anderson, Alexander Pfeffer, Evan Feinberg, and Carl Glen Henshaw*

*U.S. Naval Research Laboratory Naval Center for Space Technology, Washington, DC, United States*

**samantha.h.chapin.civ@us.navy.mil*

## Abstract

Space robotic assembly and servicing are crucial capabilities for creating and maintaining in-space infrastructure for sustained operations on-orbit and for exploration of other celestial bodies such as the Moon. There is flight heritage for space robotic assembly/servicing, but largely these operations have been in conjunction with astronaut operational time and ground support through teleoperation. This paper explores training reinforcement learning policies in simulation to control an example servicing spacecraft’s free-flying motion and robotic manipulation in parallel. These policies are experimentally evaluated using a planar free-flying servicer platform on a ground testbed, with performance compared against classical control methods.

## 1. Introduction

Robotic in-space servicing, assembly, and manufacturing (ISAM) is a crucial capability for creating and maintaining the orbital and surface infrastructure for sustained space operations. There is flight heritage of utilizing robotics for in-space assembly and servicing, but largely these operations have been in conjunction with astronaut operational time and ground support through teleoperation. Transitioning to fully autonomous robotic operations in space will enable the capability to continue to build larger scale structures and infrastructure and service existing assets. This work explores using reinforcement learning (RL) to simultaneously control free-flying motion and robotic manipulation to enable autonomous ISAM operations for a servicing spacecraft. This locomanipulation task increases complexity when the robotic arm is similar in scale to the spacecraft bus as seen in this ground testbed. The RL policy was trained using NVIDIA Omniverse Isaac Lab to observe the state of the servicer and control the thrusters and robotic arm positions, rewarding successful completion of a given task. This method of RL training was previously validated with in-space testing on the Astrobee free-flying robot on-board the International Space Station (ISS) in 2025 **[1]**. The example task for this new experimentation is to control the combined servicer base and arm motion to move the spacecraft and robotic arm such that the end effector of the robotic arm can reach a goal position outside of the servicer’s initial reach. These locomotion and manipulation policies were trained in a simulated environment with full 6 degree-of-freedom (6DOF) motion control. Subsequently the policies were validated with hardware testing on the U.S. Naval Research Laboratory’s Gravity Offset Table (GOT) where 3DOF free-flying motion can be achieved by placing the test spacecraft on air bearings and commanding on-board thrusters for directed motion. NRL’s Wide-area Autonomous Robotic Group (WARG) free-flyer testbed was used as the base for this example servicer with a Kinova 7DOF robotic arm mounted to the top plate. A PhaseSpace metrology system was utilized to provide feedback for the motion of the servicer on the GOT and validate successful completion of the mock-spacecraft base motion and robotic arm end effector motion tasks. Results from the ground testing show an initial steppingstone in proving out more complex ISAM tasks with this simulation and ground servicer testing pipeline.

## 2. Background

The advancement of In-space Servicing, Assembly, and Manufacturing (ISAM) is aimed to enable the creation of larger than ever space structures, the ability to maintain and upgrade spacecraft, and the production of assets at the operational site on-orbit or on the surface of places such as the Moon and Mars. There are examples of space heritage for robotic ISAM missions discussed in the background sections below but there are many more proposed future missions using a variety of robotic architectures.

## 2.1. Space Robotics

Robotics has a long history of aiding space exploration from the International Space Station (ISS) to Mars. The level of autonomy utilized is proportional to the calculated additional risk of utilizing a new autonomous algorithm and the need for a task to be done autonomously since it cannot be achieved with a human in-the-loop due to communication delays. For example, one can look at the progression of Canadarm iterations on-orbit. The first Canadarm, a 6 degree of freedom (DOF) 15-meter-long robotic arm [2], was mounted inside Space Shuttle payload bays and teleoperated by astronauts to assembly the International Space Station (ISS) [3] on-orbit [4], shown in Figure 1 (a). Today Canadarm2, a 7 DOF 17-meter long arm [2], is used on the ISS, controlled by astronauts or the ground station, to perform a variety of tasks such as the grapple and berthing of visiting vehicles, performing maintenance, and moving equipment around the exterior of the ISS [5]. Canadarm2 also teams up with other robots to complete tasks such as Dextre, a dexterous end effector (EE) that allows for complex manipulation tasks [6], shown in Figure 1 (b), and the Mobile Base System, a work platform and storage location, that is mounted to the Mobile Transporter rail car to allow the transportation of Canadarm2, equipment, astronauts, etc. to 8 worksites across the ISS with support for power and data transfer [7]. Canadarm3, a 7 DOF 8.5-meter-long arm, is in development for the Lunar Gateway [8] and is intended to be primarily autonomously controlled with options for astronaut or ground teleoperation [2]. Additionally, there is heritage of autonomous robotic operations on terrestrial bodies such as Mars with the most recent Perseverance rover [9], with a 2.1 meter 5 DOF robotic arm [10], and Ingenuity helicopter [11]. The continued use over decades of space operations and future operations of various iterations of a 5-7 DOF robotic arms on-orbit and on other planets shows the heritage and need for continued robotic operations in-space.

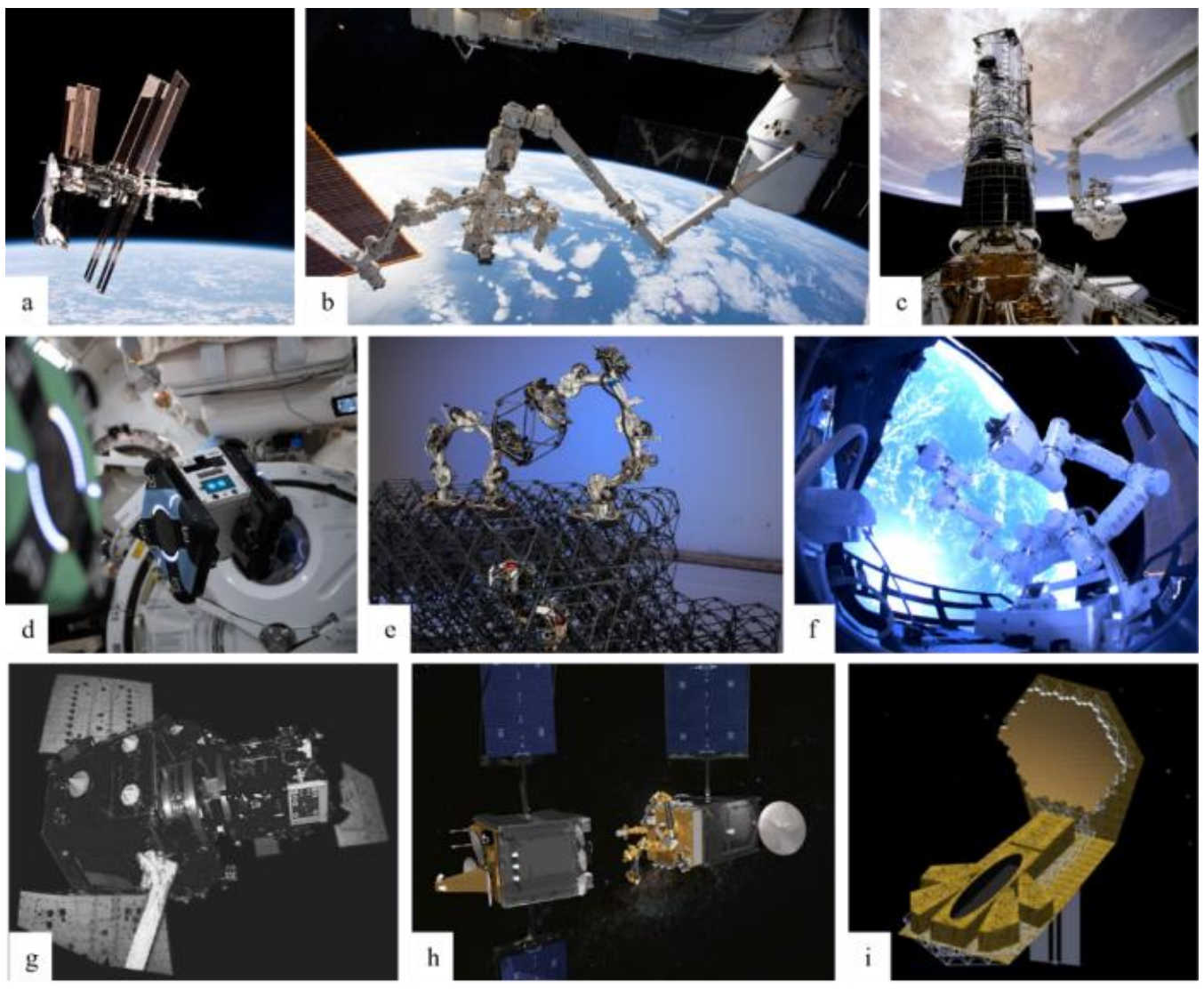

Figure 1: Background space robotics photos. (a) Space Station docking to the ISS, Credit: NASA *[12]* (b) Canadarm2 and Dextre robots on the ISS, Credit: NASA *[13]* (c) Hubble Space Telescope being repaired by astronauts, Credit: NASA *[14]* (d) Astrobee testing inside the ISS, Credit: NASA *[15]* (e) NASA in-space assembly ground demonstration with a team of robots, Credit: NASA *[16]* (f) GITAI ISAM demo on the outside of the ISS, Credit: GITAI *[17]* (g) Orbital Express ASTRO and NextSat mated in-space, Credit: DARPA/Boeing/MDA (h) Concept operations for DARPA’s Robotic Servicing of Geosynchronous Satellites mission, Credit: DARPA *[18]* (i) in-Space Assembled Telescope mission concept photo, Credit: NASA *[19]*

## 2.2. In-Space Servicing, Assembly, and Manufacturing

In-space Servicing, Assembly, and Manufacturing (ISAM) techniques have been utilized for large scale space missions such as the ISS [3] and Hubble Space Telescope (HST) [14], shown in Figure 1 (c), before but have recently been highlighted as a way of expanding the space ecosystem and making it more sustainable and evolvable. In 2023, the Consortium for Space Mobility and ISAM Capabilities (COSMIC) was established as a direct response to the White House’s 2022 National ISAM Implementation Plan [20] to make ISAM a routine part of mission lifecycles and the overall space architecture [21]. The ISAM 2025 State of Play [22] lists the state-of-the-art (SOA) for ISAM capabilities. There are a multitude of review papers that look at robotics for in-space grappling and manipulation [23] [24], servicing [25] [26] [27], assembly [28] [29], and manufacturing [30] and the proposed benefits of these missions to the space economy [31]. In addition, there was recently an initial demo of robotics for ISAM by GITAI outside the ISS in 2024 [17], shown in Figure 1 (f). Studies have investigated how robotic ISAM not only enables the creation of space structures that are too large to fit in a single launch but also enables more cost effective, lower risk, and more flexible and evolvable science such as the in-Space Assembled Telescope (iSAT) Study [19], shown in Figure 1 (i).

## 2.3. Robotic ISAM

Efforts to advance robotics for ISAM have been in development for decades [32] and cover a wide variety of concept missions and applications. Some recent examples span research across a variety of NASA centers, international efforts, and academic research. NASA Ames Research Center (ARC) developed teams of robots that can crawl through and walk along a repeated periodic truss structure to collaborate to assemble a variety of final structures [16], shown in Figure 1 (e). NASA Langley Research Center (LaRC) used teams of robots to assemble truss structures strut-by-strut for in-space [33] and lunar applications [34]. NASA Jet Propulsion Laboratory (JPL) used an end-over-end walking robotic arm to move payloads along a persistent platform [35] and assembling an antenna [36]. Additionally, the European Union funded demonstrations for Prototype of an Ultra Large Structure Assembly Robot (PULSAR) which included a telescope mirror prototype assembly demo in a neutral buoyancy tank [37]. There has even been research into using free-flyers as a swarm to create the large spacecraft, such as Caltech’s Autonomous Assembly of a Reconfigurable Space Telescope (AAReST) concept [38]. The goal is to one day change nominal space operations from teleoperated or heavily human monitored tasks to autonomous robotic operations with only higher-level human supervision.

## 2.4. In-Space Free-Flyers

Free-flying inspection, assembly, and servicing of spacecraft are not new concepts but are not the prevalent form of robotic architecture used for maintaining assets in space today. Arguably the assembly of the ISS and servicing of HST were performed by a free-flyer with a robotic arm, the Space Shuttle with Canadarm1. Since the retiring of the Space Shuttle the main free-flyer examples are resupply vehicles such as the Dragon crew and cargo spacecrafts [39] that service the ISS. The main maintenance operations on the ISS are performed by the Canadarm2, a crawling long robotic arm, and astronauts on extravehicular activity (EVA) space walks. Previous free-flying inspection was demonstrated by AERCam Sprint in 1997 when it was deployed from the Space Shuttle [40]. In 2007 a flight demonstration called Orbital Express was conducted using a robot arm mounted to a free-flying spacecraft to grapple, mate, and transfer On-Orbit Replaceable Unit (ORU) to a client spacecraft [41], shown in Figure 1 (g). Ongoing missions such as Robotic Servicing of Geosynchronous Satellites (RSGS) [42], shown in Figure 1 (h), and the cancelled On-orbit Servicing, Assembly, and Manufacturing 1 (OSAM-1) [43] are focused on advancing satellite servicing capabilities. There have also been free-flyers tested inside the interior of the ISS, the Synchronized Position Hold Engage Reorient Experimental Satellites (SPHERES) [44] and Astrobees [45], shown in Figure 1 (d), on a variety of servicing tasks such as inspection, simultaneous localization and mapping (SLAM), and handrail grappling with a small robotic arm. In addition, there are efforts to use CubeSats for free-flyers for in-space inspection, such as the NASA Johnson Space Center’s (JSC) Seeker [46] and Realizing Rapid, Reduced-cost high-Risk Research (R5) [47], and for small scale servicing utilizing small robotic arms such as Autonomous Mobile On-orbit Diagnostic System (AMODS) [48]. Finally, the Consortium for Execution of Rendezvous and Servicing Operations (CONFERS) published a best practices document entitled, “CONFERS Recommendations for Best Practices, Functional Requirements, and Norms for Prepared Free-Flyer Capture and Release” [49].

## 2.5. Free-Flyer Ground Testing to ISAM Applications

Free-flyer operations can be simulated using a variety of software’s, such as the Robotics Operating System (ROS) and Gazebo used for Astrobee [50], and then tested on the ground using a variety of zero-g simulation techniques, including air-bearing tables [51] [52], 6 DOF motion platforms, neutral buoyancy, and zero-G aircraft [23]. Methods for the design [53], dynamics [54], motion planning [55], and control [56] of free-flying systems with space robot manipulators has been thoroughly researched and tested for tasks such as manipulating objects [57] [58], assembling large structures [59] [60], and servicing [61] [62]. Therefore, it is important to compare these types of proposed free-flyer missions against other more recently used structure-locked methods to see the pros and cons of the architectures when considering future large scale ISAM efforts.

# 3. Materials and Methods

## 3.1. Simulation Training

Utilizing NVIDIA Omniverse Isaac Lab a RL policy can be trained in a simulated environment, then validated via ground testing, and finally tested in-space. This methodology was proven out with NASA Astrobee testing [1] to control the motion of an in-space free-flying robot on-board the International Space Station, as shown in Figure 1. This simulation allows for the variation of the environment to match the desired implementation environment such as setting zero-gravity to simulate in-space testing or setting friction between a test article and the table to be zero for 3-DOF free-flying motion to simulate ground granite table GOT testing. Additionally, parameters within the training can be varied based on uncertainties to create more robust RL policies, such as the mass of a robot, the friction of the joints, starting and ending conditions of the task, etc.

## 3.2. Ground Testing Setup

The Space Robotics & Rendezvous and Proximity Operations Lab (SRRL) at the Naval Research Laboratory is a state-of-the-art facility with multiple interconnected testbeds that advance the development of space robotics and RPO systems. The primary testbed for frictionless operations is the Gravity Offset Testbed (GOT), shown in Figure 2. This system consists of an air bearing table, a gravity offloading system, and a PhaseSpace precision motion tracking system.

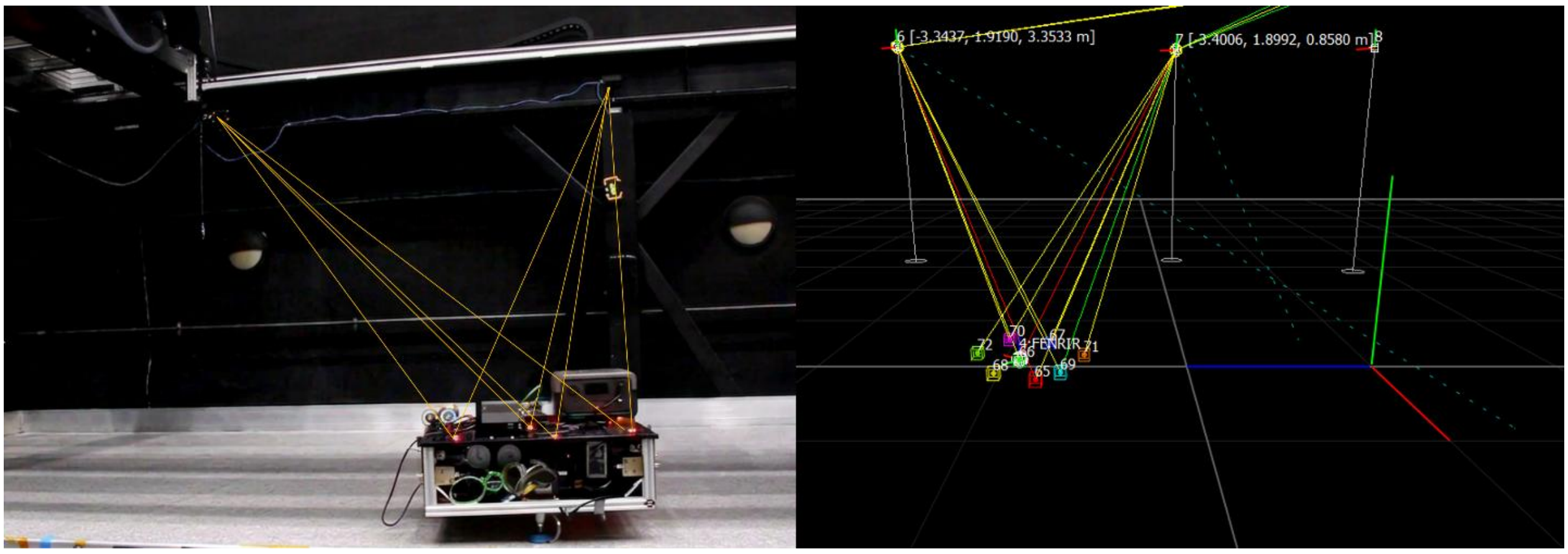

Figure 2: NRL’s Gravity Offset Testbed (GOT) with PhaseSpace Motion Capture System tracking markers on the Wide-Area Robotics Group (WARG) free-flying sled.

The air bearing table is a Precision Granite 609.6 cm x 457.2 cm x 45.72 cm granite surface, precision-milled to AA-laboratory-grade flatness, yielding ±0.04572 mm surface accuracy between the highest and lowest points. The 34,927 kg granite slab is climate-controlled to prevent warping from thermal changes and precision-leveled to <0.004 degrees. This level of accuracy allows the air bearing test article to float in a near-frictionless, 3 degree-of-freedom (DOF) environment.

The PhaseSpace Motion Capture System surrounds NRL’s GOT, enabling real-time 960Hz sub-millimetric pose estimation of many targets. The exact system setup for this test campaign is nine static cameras, and eight active, pulsing LED targets. In-house algorithms utilize the available PhaseSpace Application Programming Interface (API) to create rigid bodies at specific coordinate frames of interest. After calibration, PhaseSpace can track these rigid bodies with an accuracy of 1mm and 0.1degrees. PhaseSpace was used as the pose feedback for closed-loop control of the WARG units designed for testing.

## 3.3. Free-Flyer Manipulation Servicer Testbed

The primary test article is a commercial Kinova Gen 3 ultra-lightweight, 7 DOF robotic arm attached to a cold-gas-propelled WARG air-bearing sled, shown in Figure 3. The WARG air-bearing sled is an in-house developed system consisting of a 24”x24” optical plate with 1-inch spaced ¼-20 bolt holes allowing for independent payload attachment. Each face of the sled has a pair of 0.4N cold-gas thrusters. These are fed by a regulated 90 PSI compressed nitrogen line. The eight thrusters are independently controlled via PARKER G7 solenoids, commanded by an Arduino Teensy 4.1 microcontroller and MIKROE 1370 relays. The system is supported by 3 New Way 65mm flat round air bearings fed by a separately regulated 60 PSI compressed nitrogen line.

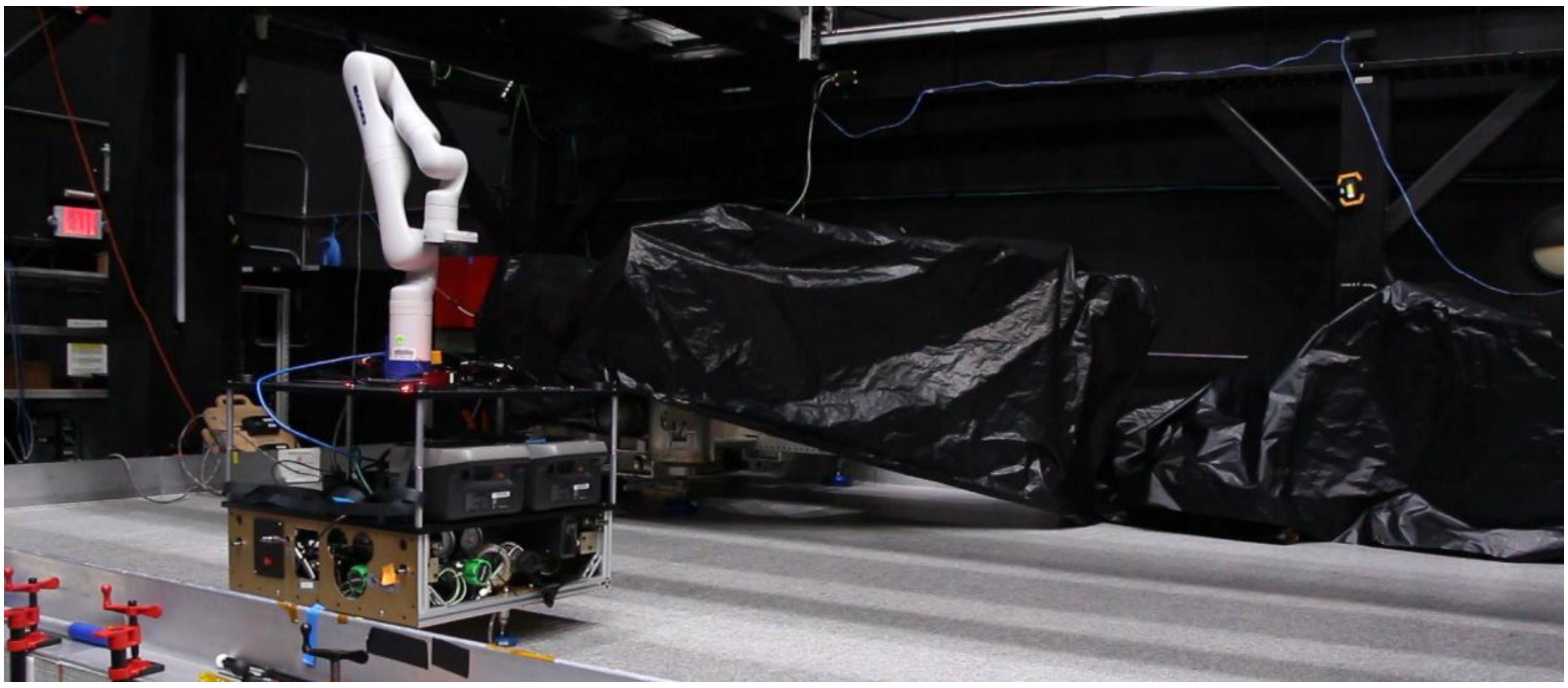

Figure 3: Servicer testbed on NRL’s Gravity Offset Testbed (GOT) that tests free-flying and manipulation using the Wide-Area Robotics Group (WARG) free-flying sled and Kinova robotic arm manipulator.

On the WARG, a Jetson Orin runs the Sled Daemon, a multithreaded Python control service with a nominal 50Hz Guidance Navigation Control (GNC) loop, launched under Linux real-time First In First Out (FIFO) scheduling. On a nearby ground control computer, a python server, functions as the operational front-end. The control computer communicates with the WARG via an offline router, sending it PhaseSpace pose data. It has buttons that operators click, including “float”, “send trajectory”, and “stop” to change the Sled Daemon’s machine state. Within the Daemon are three primary functions for GNC, a state estimator, a controller and an allocator, see Figure 4.

The state estimator is an Alpha-Beta filter. At each time step, the controller output is either a force-torque or a delta-velocity wrench computed from tracking error. A wrench is a three-element vector, dictating the loads the controller wants to apply to achieve the command. The allocator transforms the desired wrench into physical thruster firing commands for the Teensy. The allocator works by choosing the thruster combination that best matches the input plus residual wrench. Residual wrenches are optionally tracked from previous fires. Both the RL and Impulse (classic) controller use the same allocator: one solenoid is allowed to fire at each time step, with a residual carried forward.

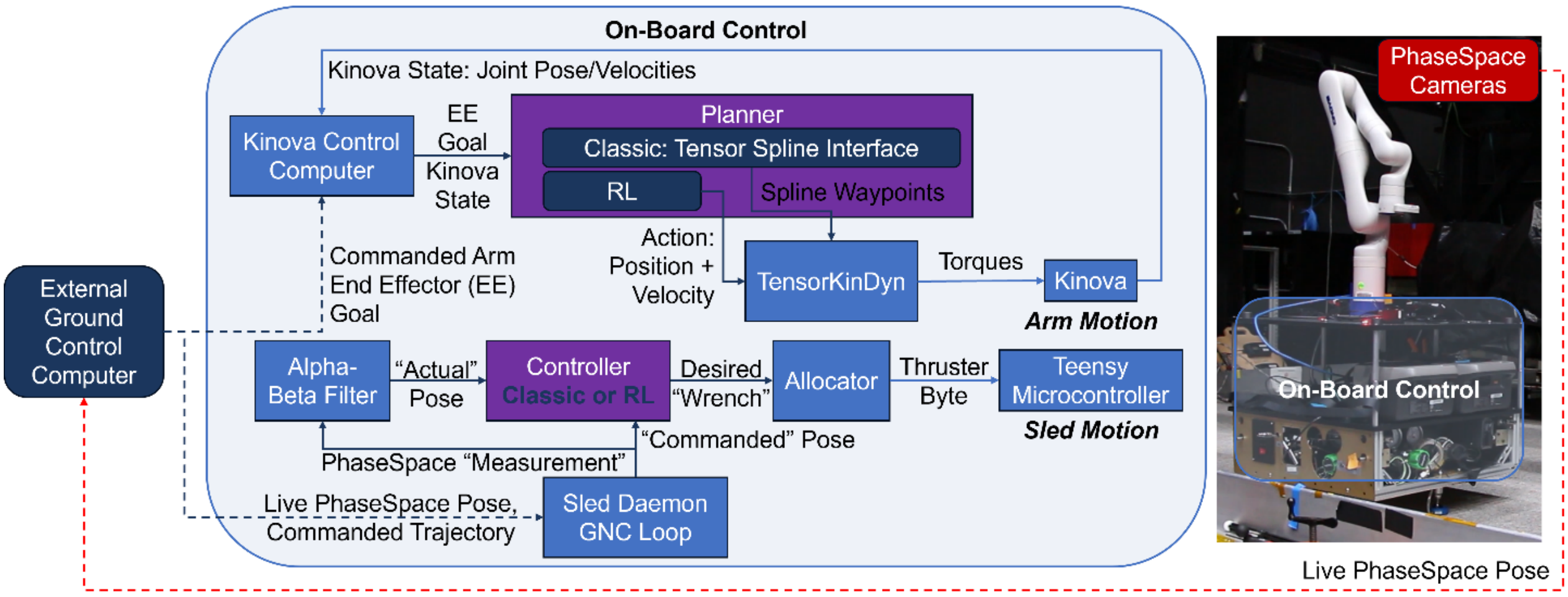

Figure 4: High level testing software architecture. Operators command a trajectory from external ground control computer. That trajectory and PhaseSpace data go into the GNC loop, which outputs to the Teensy which thruster should fire at each time step to control sled motion. In parallel an end effector goal is sent to the Kinova control computer and then either classical or RL control is used to create arm motion.

To control the Kinova robotic arm an additional control computer was placed on the sled which was sent goal end effector cartesian commands from the external control computer. The Kinova control computer was getting live telemetry from the robotic arm in terms of its state (joint pose/velocities) and commands could be run to either control the arm with classical or RL planner. If classical controls were implemented a tensor spline interface was used to send spline waypoints. Both classical and RL planners utilize the classical TensorKinDyn controller to command the arm at the torque level, further described in Section 3.4.2.

## 3.4. Classical Control Baseline

To create a baseline to compare the RL policies against, classical controllers for the free-flying motion and robotic arm manipulation were run in parallel.

### 3.4.1. Free-Flying Classical Control

The impulse classical controller applies a Proportional, Integral, Derivative (PID) gain to the WARG position and velocity error signal. The output of the PID equation is in units of acceleration. That acceleration is multiplied by the timestep, dt, resulting in a desired delta-v. For one thruster active-at-a-time, there are nine possible thruster delta-velocities. For two thrusters, there are 37 (and so on). The allocator compares the desired delta-v against all available thruster combination delta-velocities and finds the minima via a cost function that weighs closest delta-v with an optional penalty for switching thrusters. The difference between the selected combination and the desired delta-v is carried to the next time step as the residual.

### 3.4.2. Manipulation Classical Control

The robotic arm is controlled using a classical two-layer scheme composed of resolved-rate motion control in Cartesian space and computed-torque control in joint space. The manipulator dynamics are written as

$$M(q) + C(q, \dot{q})\,\dot{q} + E(q, \dot{q}) = \tau,$$

where $M(q)$ is the positive-definite inertia matrix, $C(q, \dot{q})\dot{q}$ contains the Coriolis and centrifugal terms, $E(q, \dot{q})$ collects gravity, friction, and other modeled generalized forces, and $\tau$ is the vector of commanded joint torques.

The inner-loop joint controller uses computed torque:

$$\tau = \widehat{M}(q)\,v + \hat{C}(q, \dot{q})\dot{q} + \widehat{E}(q, \dot{q}),$$

with $v = \ddot{q}_d + K_d(\dot{q}_d - \dot{q}) + K_p(q_d - q)$, where $q_d$ is the desired joint trajectory. Under ideal modeling, this yields the closed-loop error dynamics $\ddot{e} + K_d\dot{e} + K_p e = 0, e = q - q_d$, so the joint tracking error converges to zero for positive-definite gains.

The commanded joint velocity $\dot{q}_c$ is computed by resolved-rate control from a desired Cartesian tracking error: $\dot{q}_c = J^\dagger(q)\left(\dot{x}_d + \Gamma(x_d - x)\right), \ \Gamma = \Gamma^\top \succ 0$ where $J(q)$ is the manipulator Jacobian. To improve robustness near kinematic singularities, a damped least-squares pseudoinverse is used, $J_\lambda^\dagger = J^\top(JJ^\top + \lambda^2 I)^{-1}$, with Gaussian damping applied so that the damping factor increases as the singular values of $J$ decrease. This reduces excessive joint velocities near singular configurations while preserving the nominal inverse behavior away from singularities.

In summary, the outer loop converts Cartesian tracking commands into joint references, while the inner computed-torque controller compensates for the manipulator dynamics and enforces stable joint-space tracking.

The classical control loop computes joint torques according to the above control laws and interfaces with the robotic arm at 1kHz. Reference motions can be generated either through tensor-spline path planning or through online updates from the RL policy at a configurable rate, allowing compensation for observation delays introduced by the hardware.

## 3.5. Reinforcement Learning

In the RL-based formulation, selected components of the classical control architecture are replaced by reinforcement learning. Specifically, the manipulation module replaces tensor-spline path planning with an RL policy, while the free-flying module uses an RL controller as a drop-in replacement for the classical PID. Separate RL policies were trained for free-flying motion and robotic arm manipulation, and these policies were then deployed in parallel during testing. Both trainings were completed using NVIDIA Omniverse Isaac Lab v2.3.2 [63] and a Deep Reinforcement Learning (DRL) Proximal Policy Optimization (PPO) [64] actor-critic algorithm, shown in Figure *5*. Each task was set up by defining observations the respective robots can make, the actions to be commanded at each time step, and the rewards for a given task.

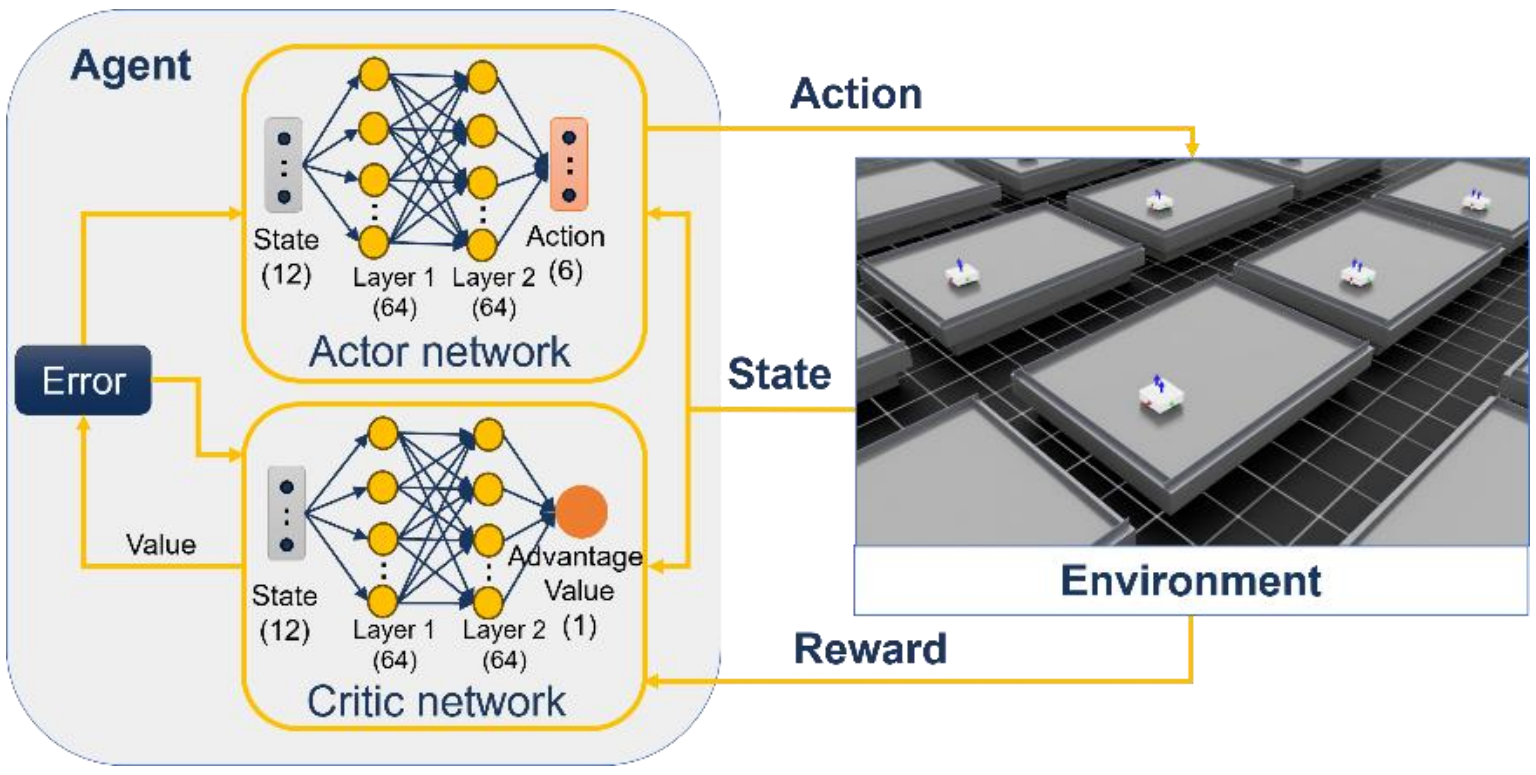

Figure 5: Deep Reinforcement Learning (DRL) Proximal Policy Optimization (PPO) actor-critic algorithm.

### 3.5.1.Free-Flyer RL Control

For the free-flying training a similar setup to that used in the Astrobee experimentation [1] was utilized. The simulated WARG sled observed its current linear and angular velocity and position and orientation error from its current position to the desired goal, shown in Figure 6. The policy was able to command a force and torque action to move the sled and was rewarded for minimizing linear and angular velocity and position and orientation error. Note the sled was trained with an effective mass of the estimated servicer including the robotic arm but was not trained with an attached robotic arm. Additionally, a curriculum [65] was utilized to gradually increase the difficulty of the task, by increasing the starting pose error and varying mass.

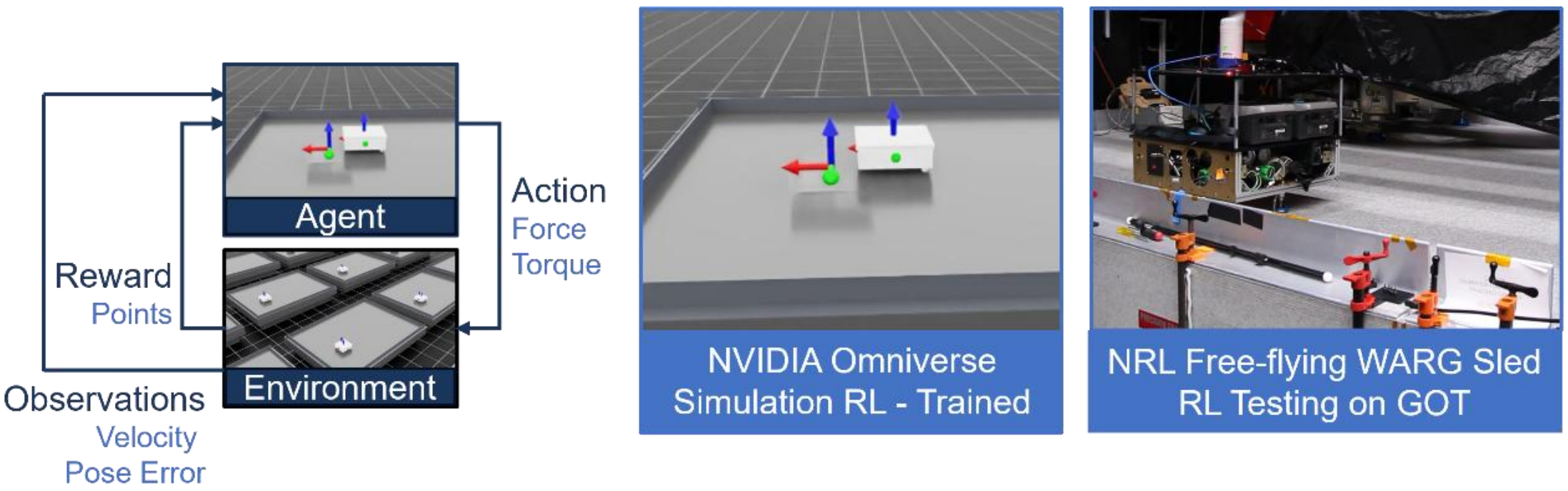

Figure 6: Free-Flying Reinforcement Learning Training Loop and Deployment in Simulation and Hardware

For hardware testing, the RL controller is essentially a drop-in replacement for the classic PID, using the same front and backend architecture shown in Figure 4. The RL policy outputs a continuous force-torque wrench. The allocator compares that force-torque wrench plus the residual wrench from previous steps against all available thrust combinations. The closest combination is sent to the Teensy and a force-torque residual is carried forward.

### 3.5.2.Manipulation RL Control

For the robotic arm control a baseline manipulation task of trying to have the robot arm reach a goal end effector pose, as shown in Figure 7. The policy takes the relative joint position and velocity, end effector pose error compared to the goal, and the previous actions as observations. The policy outputs a resolved-rate motion control (RRMC) based differential inverse kinematics (IK) position and velocity action including cartesian pose deltas and cartesian velocities. The rewards are focused on minimizing pose error and joint velocity, penalizing any robot link from moving too close to the table, and terminating if any velocity limits are broken.

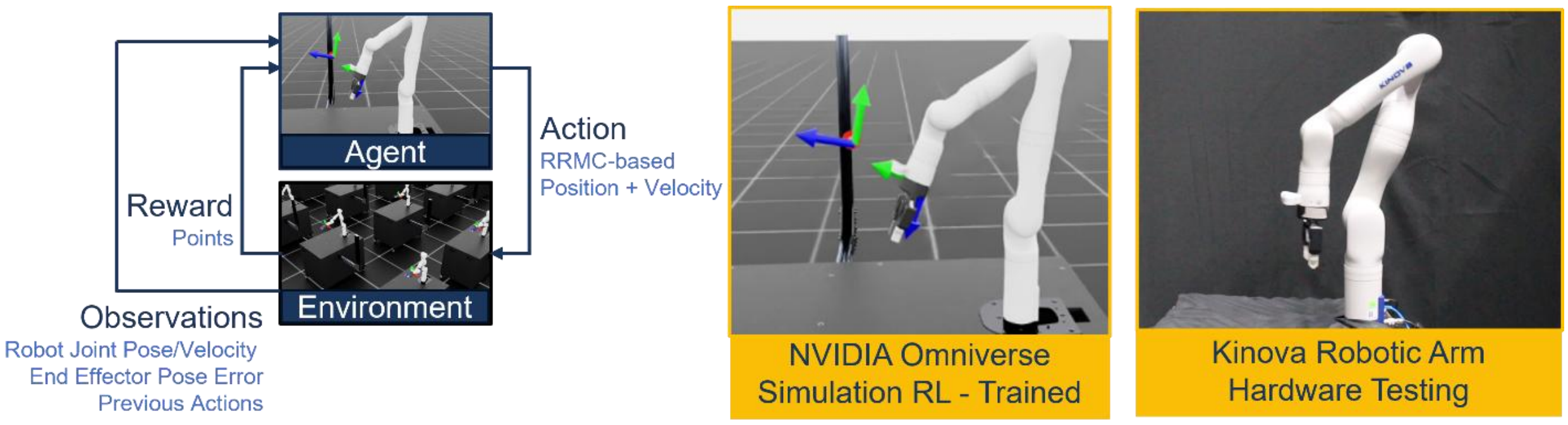

Figure 7: Manipulation Reinforcement Learning Training Loop and Deployment in Simulation and Hardware

For hardware testing the Common Architect for the Modular Evaluation of Learned Offline Trajectories (CAMELOT) pipeline [66] was utilized. CAMELOT packages the observations from the hardware telemetry to input into the policy and then replaced the tensor spline interface of the classical controller to command a cartesian motion for the end effector

## 4. Results

Two tests were performed on the GOT, the first was classically controlled independent arm and sled motion. The second was a RL driven independent arm and sled motion. The operator placed the WARG in approximately the same start location to within 1cm and 1.5deg for the two tests. The WARG was then commanded to go to the same absolute position on the table, notionally 0.65m away in Y. Shortly after commanding the WARG to move, the Kinova was commanded to move in cartesian space from retract to the same “goal” pose for both cases. Imagery of the parallel sled and robotic arm motion from both tests are shown in *Figure 8*.

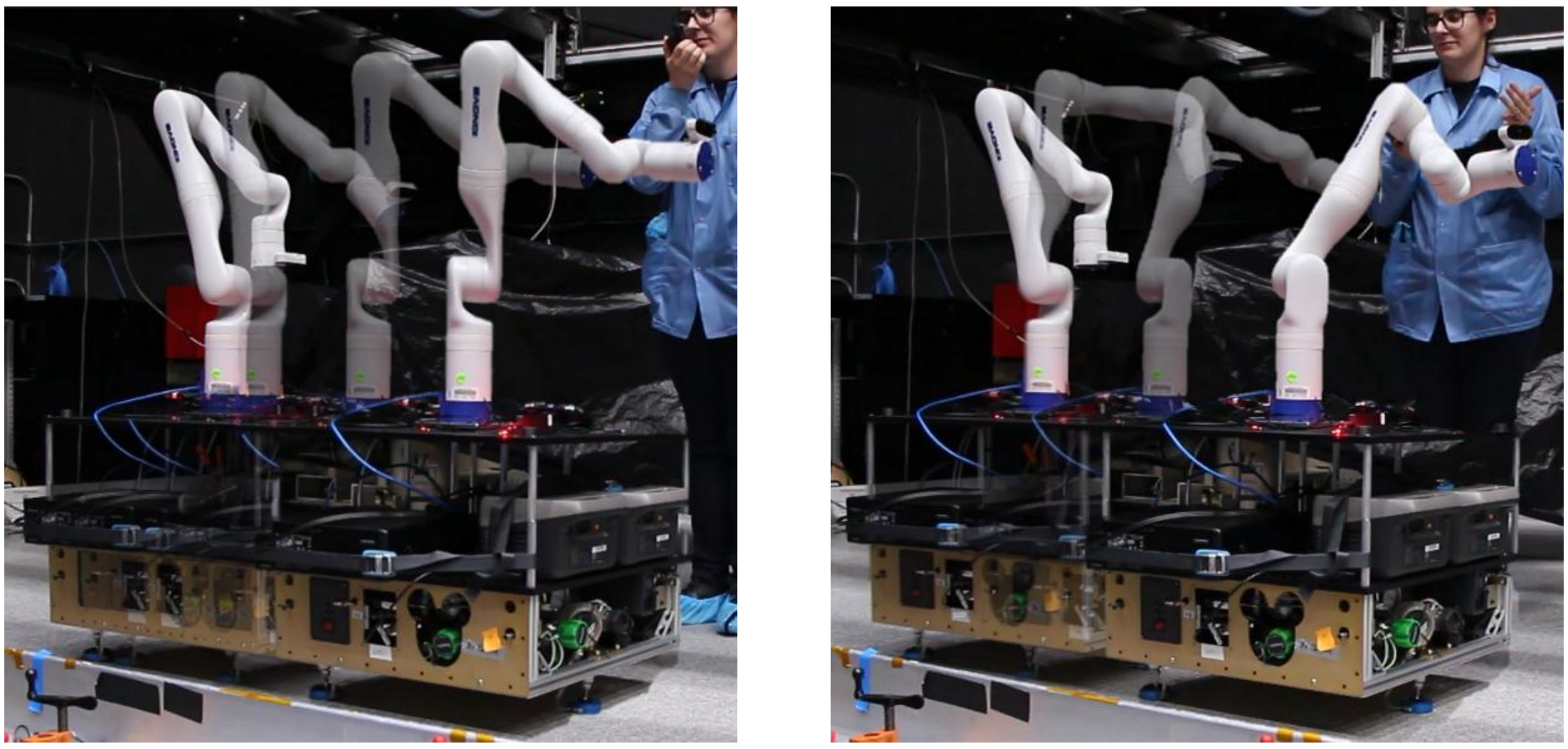

Figure 8: Classical (Left) vs RL (Right) Testing Motion

WARG performance is outlined in Table 1 below and shown in Figure 9. At a high level, the classical WARG controller outperformed the RL policy both in tracking performance and in air usage. The RL policy was trained to get to an end goal position, and so does not prioritize tracking during the trajectory, which explains the large Y tracking error Root mean squared (RMS) value seen in the table. The RL policy also does not have a concept of a “station-keeping” deadband and so attempts to keep the sled highly stationary after the trajectory is complete. This expends much more fuel than the classical controller, which uses a 20mm and 2deg deadband. Drift on the table, disturbances from the arm, and residual velocity in combination with the deadband is what caused the classic controller to accumulate a large error after just 8s of station-keeping. The test was marked “complete” just as the classic controller started firing thrusters to get back into the deadband. The number of valve openings and the steady valve-seconds are listed to further illustrate thruster utilization and to show the main digital twin model inputs for predicted air usage. The correlated digital twin model of the WARG was created through prior characterization testing. RL used ~50% more air than Classical for the 0.65m move across the table.

Table 1: Comparing Classical vs RL for WARG Sled Locomotion

| Stat | Classic | RL |
| --- | --- | --- |
| (Commanded) Trajectory | 11.4 mm X, -651.5 mm Y, -3.37° | 13.2 mm X, -663.3 mm Y, -4.65° |
| (Meas) Duration | 34.6 s | 41.9 s |
| (Meas) Error at “station-keep” transition | 2.7 mm, -0.17° | 4.1 mm, 0.44° |
| (Meas) Final Error after Xs of station-keeping (SK) | 20.8 mm, -2.09° (8.2 s of SK) | 0.8 mm, -0.06° (15.9 s of SK) |
| (Meas) Tracking Error RMS X (cross-track) | 4.5 mm | 4.5 mm |
| (Meas) Tracking Error RMS Y (in-track) | 4.6 mm | 24.3 mm |
| (Meas) Tracking Error RMS Rz (in-plane rotation) | 0.61° | 0.64° |
| (Meas) Pressure Gauge Delta (includes station keeping) | 300 psi | 600 psi |
| (Analysis) WARG digital twin Pred. Gas usage BEFORE station keeping | 279-346 psi | 487-574psi |
| (Analysis) WARG digital twin Pred. Gas usage | 299–371 psi | 709–839 psi |
| (Analysis) Estimated Pressure Usage During Trajectory | ~280psi | ~410psi |
| (Meas) Number of Valve Openings (trajectory / station-keeping)<br>*1 valve opening = 1 thruster “turned on”.* | 671 / 46 | 878 / 427 |
| (Analysis) steady valve-seconds (trajectory / station-keeping)<br>*Cumulative amount of time valves were open* | 13.5 / 1.0 valve-s | 28.6 / 13.1 valve-s |

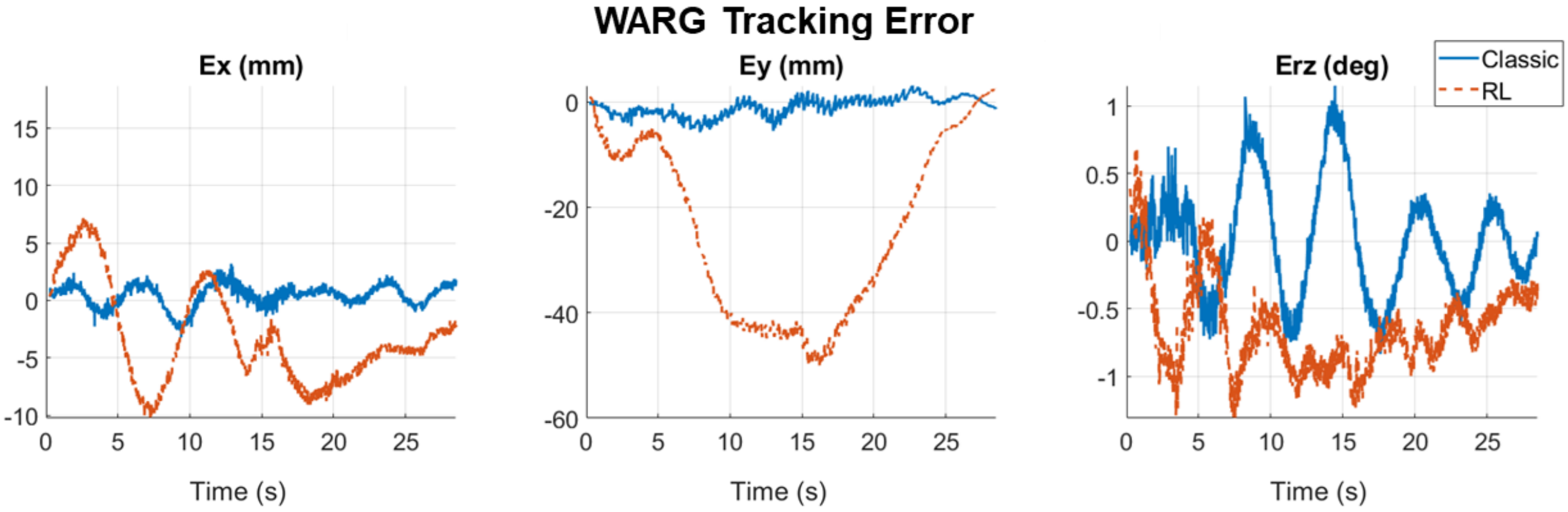

Figure 9: Controller Tracking error, as computed by the Alpha-Beta filter vs. the commanded trajectory for the Classic and Impulse controller.

*Figure 10* compares the Kinova robotic arm end effector cartesian motion controlled by the classical controller vs the RL when on the moving base. As shown, the classical controller better minimizes error to the goal end effector position, indicated by the black line, and is generally has less perturbations than the RL.

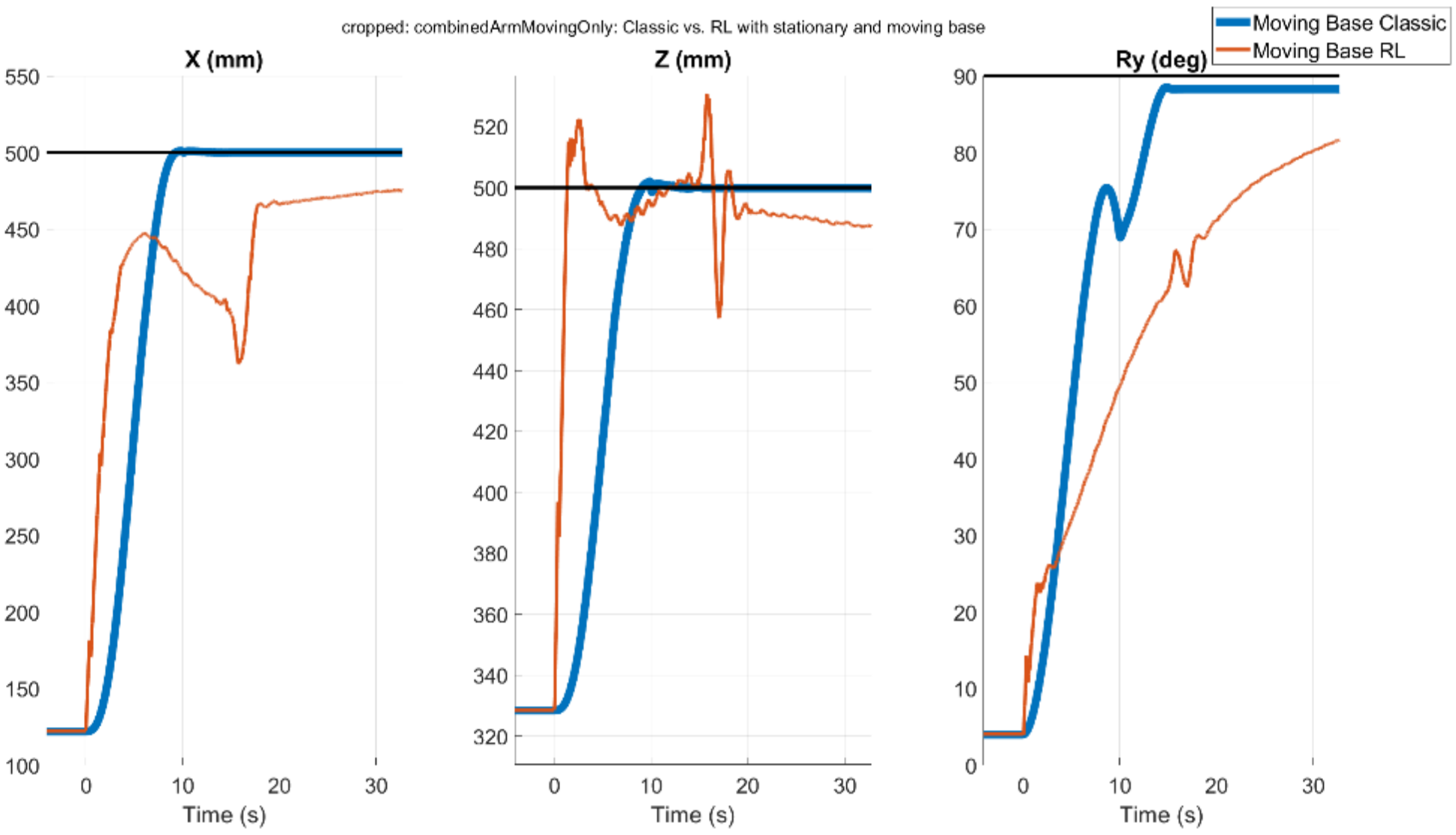

Figure 10: Comparison of Classical vs RL End Effector Control for the Kinova Robotic Arm

Finally, the sled and robotic arm performance was compared simultaneously by tracking the end effector pose in the world frame. This comparison is shown for all axes in
Figure 11 and the overall motion of the end effector in the world frame plotted in 3D in Figure 12.

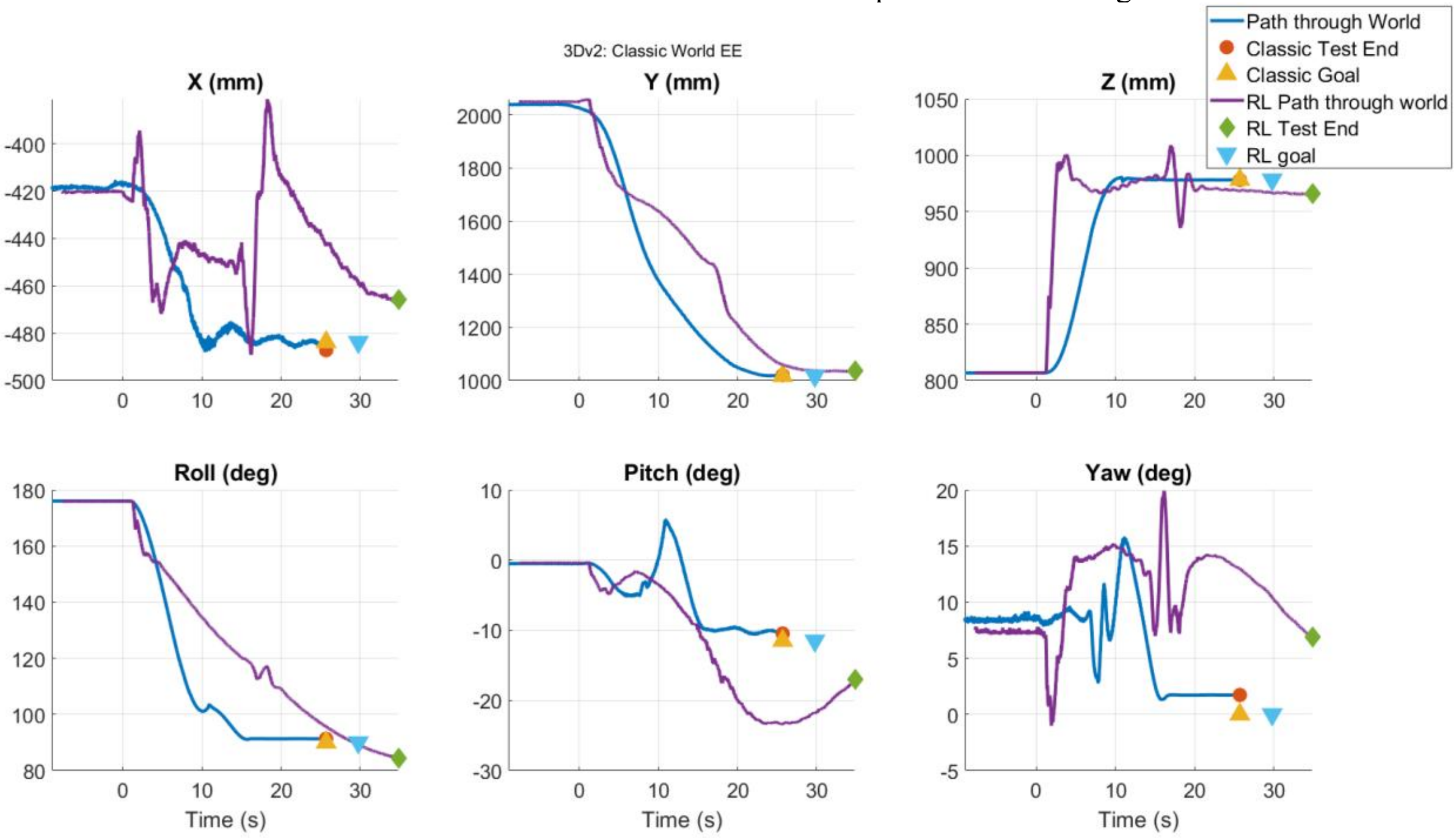

Figure 11: Comparison of end effector motion through the world frame comparing the classical vs RL performance and ability to reach desired end goal.

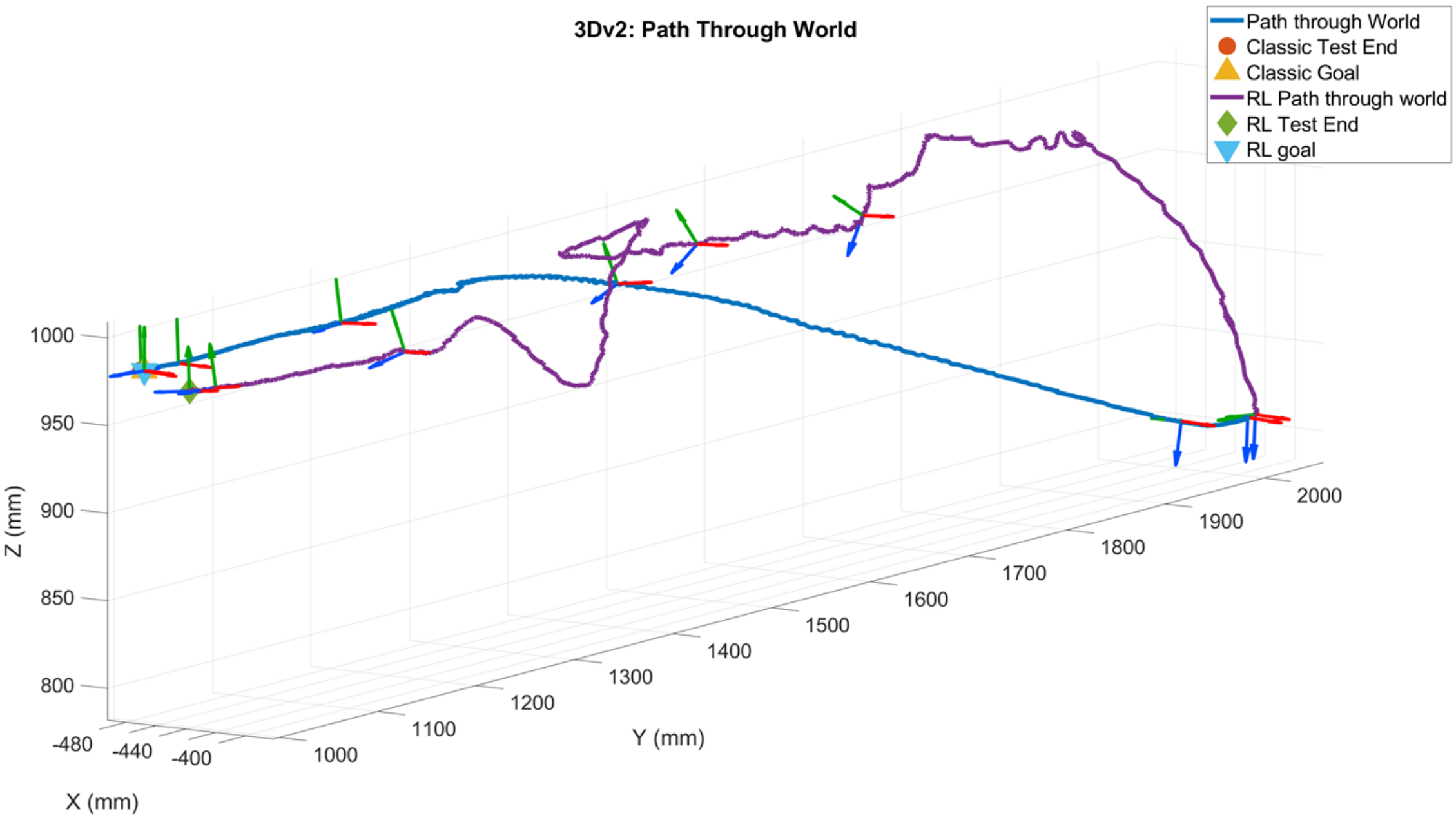

Figure 12: 3D plot of the end effector motion through the world frame, comparing the classical vs RL control.

## 5. Conclusion

Overall, these initial experiments demonstrated the feasibility of parallel sim-to-real testing for free-flying motion and robotic arm manipulation. Although the RL policies evaluated at this stage did not outperform the classical controllers, further training and parameter tuning may improve performance. In addition, because the example task was not particularly challenging for the classical approach, testing on a more dynamically complex task may better reveal the potential advantages of a robust RL policy.

### 5.1. Future Work

The next step of this research is to try combined training of the locomotion and manipulation simultaneously instead of in parallel as shown in this paper. Figure 13 (Left) shows the notional setup of such a combined experimentation with additional randomization in the simulation to create a more robust RL policy. In addition, increasing the difficulty of the task to accomplish, such as performing rendezvous proximity operations (RPO), capture, and assembly, shown in Figure 13 (Right). In addition, it would be great to get flight verification of these methods on platforms such as NASA’s Fly Foundational Robotics mission to further analyze the real spaceflight performance comparison between free-flying manipulation with classical or RL control.

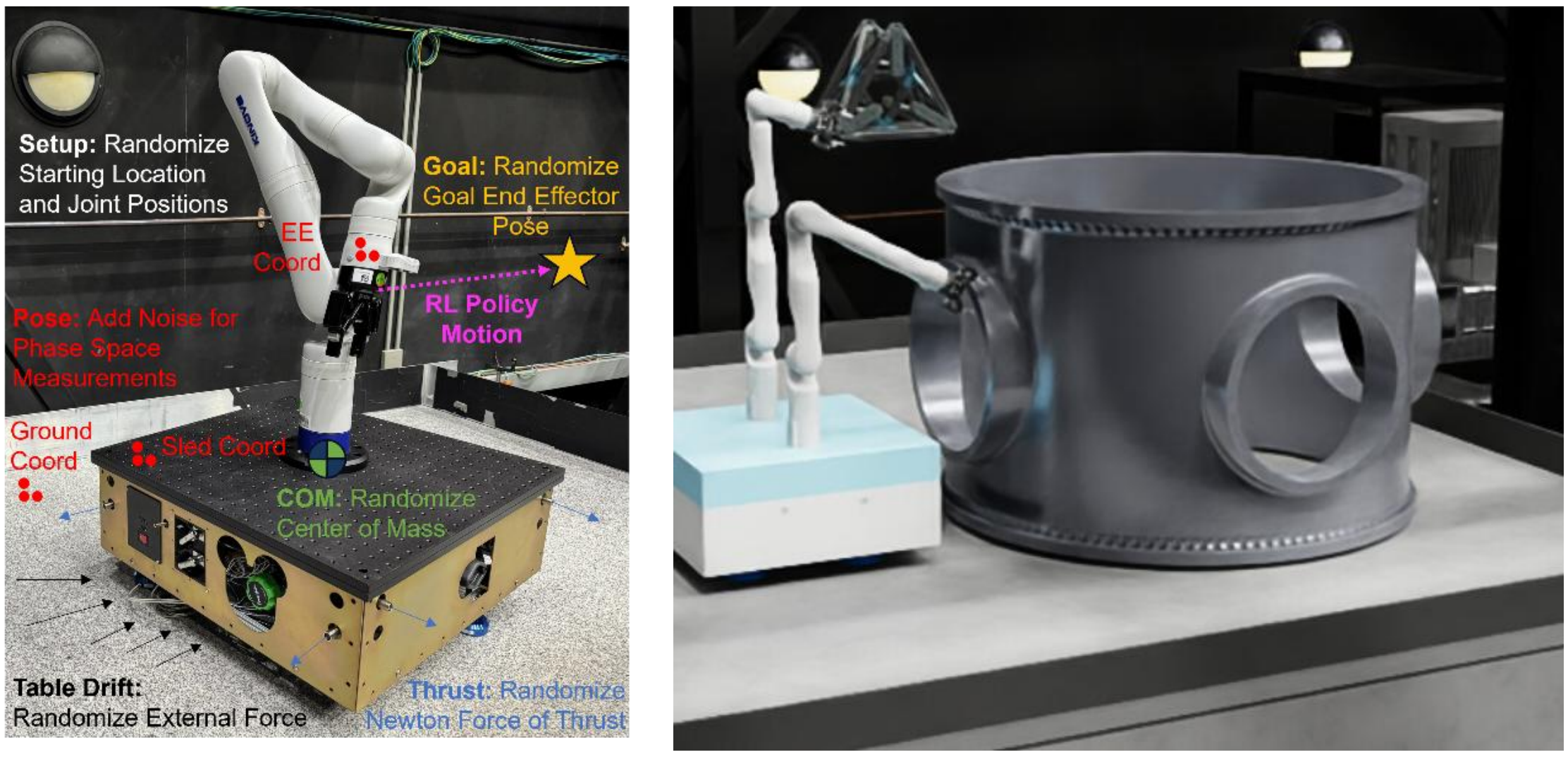

Figure 13: Future Work Plan: (Left) combined locomanipulation training and (Right) more complicated tasks.

## Acknowledgment

Thanks to Office of Naval Research (ONR) for supporting our research. Thanks to United States Naval Academy interns for work on the development of the WARG sleds: Aram Hayrapetyan, Amanda Dsola, Ava Oskui, and Landon Moore.

## References

[1] S. Chapin, K. Stewart, R. Leontie and C. G. Henshaw, "Autonomous Planning In-space Assembly Reinforcement-learning free-flYer (APIARY) International Space Station Astrobee Testing," in *International Conference on Space Robotics (iSpaRo)*, 2025.

[2] "Canadarm, Canadarm2, and Canadarm3 – A comparative table," Canadian Space Agency, 12 03 2024. [Online]. Available: https://www.asc-csa.gc.ca/eng/iss/canadarm2/canadarm-canadarm2-canadarm3-comparative-table.asp.

[3] "International Space Station," NASA, 30 January 2025. [Online]. Available: https://www.nasa.gov/international-space-station/. [Accessed 24 February 2025].

[4] "About Canadarm," Canadian Space Agency, 31 03 2021. [Online]. Available: https://www.asc-csa.gc.ca/eng/canadarm/about.asp.

[5] "About Canadarm2," Canadian Space Agency, 16 07 2024. [Online]. Available: https://www.asc-csa.gc.ca/eng/iss/canadarm2/about.asp.

[6] "About Dextre," Canadian Space Agency, 04 06 2024. [Online]. Available: https://www.asc-csa.gc.ca/eng/iss/dextre/about.asp.

[7] "About the Mobile Base System," Canadian Space Agency, 08 05 2019. [Online]. Available: https://www.asc-csa.gc.ca/eng/iss/mobile-base/.

[8] "The Lunar Gateway," Canadian Space Agency, 12 03 2024. [Online]. Available: https://www.asc-csa.gc.ca/eng/astronomy/moon-exploration/lunar-gateway.asp.

[9] V. Verma and et al., "Autonomous robotics is driving Perseverance rover’s progress on Mars," *Science Robotics,* vol. 8, no. 80, 2023.

[10] "Robotic Solutions That Enable The Most Visionary Missions in Space," Motiv Space Systems, 2023. [Online]. Available: https://motivss.com/products-capabilities/robotics/. [Accessed 24 February 2024].

[11] T. Tzanetos and et al., "Ingenuity Mars Helicopter: From Technology Demonstration to Extraterrestrial Scout," in *2022 IEEE Aerospace Conference (AERO)*, Big Sky, MT, USA, 2022.

[12] "International Space Station," Britannica, [Online]. Available: https://www.britannica.com/topic/International-Space-Station. [Accessed 24 February 2025].

[13] "The Engineering Feat: ISS Robotics," ISS National Laboratory, 13 January 2020. [Online]. Available: https://issnationallab.org/education/the-engineering-feat-iss-robotics/. [Accessed 24 February 2025].

[14] "Hubble’s Repair Team Gets to Work," NASA, 30 June 2011. [Online]. Available: https://science.nasa.gov/missions/hubble/hubbles-repair-team-gets-to-work/. [Accessed 24 February 2025].

[15] "Astrobee," NASA, 23 February 2024. [Online]. Available: https://www.nasa.gov/astrobee/. [Accessed 24 February 2025].

[16] C. E. Gregg and et al., "Ultralight, strong, and self-reprogrammable mechanical metamaterials," *Science Robotics, Manufacturing,* 2024.

[17] "GITAI Completes Fully Successful Technology Demonstration Outside the ISS," GITAI, 19 March 2024. [Online]. Available: https://gitai.tech/2024/03/19/gitai-completes-fully-successful-technology-demonstration-outside-the-iss/. [Accessed 24 February 2025].

[18] G. Roesler, P. Jaffe and G. Henshaw, "Inside DARPA’s Mission to Send a Repair Robot to Geosynchronous Orbit," IEEE Spectrum, 8 March 2017. [Online]. Available: https://spectrum.ieee.org/inside-darpas-mission-to-send-a-repair-robot-to-geosynchronous-orbit. [Accessed 24 February 2025].

[19] R. Mukherjee and et al., "When is it Worth Assembling Observatories in Space?," Jet Propulsion Laboratory, California Institute of Technology, 2019.

[20] I. I. W. GROUP, "NATIONAL IN-SPACE SERVICING, ASSEMBLY, AND MANUFACTURING IMPLEMENTATION PLAN," NATIONAL SCIENCE AND TECHNOLOGY COUNCIL, December 2022.

[Online]. Available: https://cosmicspace.org/wp-content/uploads/2025/01/NATIONAL-ISAM-IMPLEMENTATION-PLAN.pdf. [Accessed 12 February 2025].

[21] "About Consortium for Space Mobility and ISAM Capabilities (COSMIC)," The Aerospace Corporation, 2024. [Online]. Available: https://cosmicspace.org/about-cosmic/. [Accessed 12 February 2025].

[22] D. e. a. Arney, "In-space Servicing, Assembly, and Manufacturing (ISAM) State of Play," 2025. [Online]. Available: https://ntrs.nasa.gov/citations/20250008988.

[23] C. G. Henshaw, S. Glassner, B. Naasz and B. Roberts, "Grappling Spacecraft," *Annual Review of Control, Robotics, and Autonomous Systems,* vol. 5, pp. 137-159, 2022.

[24] E. Papadopoulos, F. Aghili, O. Ma and R. Lampariello, "Robotic Manipulation and Capture in Space: A Survey," *Frontiers in Robotics and AI,* vol. 8, 2021.

[25] "On-Orbit Satellite Servicing Study Project Report," National Aeronautics and Space Administration Goddard Space Flight Center, 2010.

[26] D. King, "SPACE SERVICING: PAST, PRESENT AND FUTURE," in *6th International Symposium on Artificial Intelligence and Robotics & Automation in Space: i-SAIRAS 2001*, Canadian Space Agency, St-Hubert, Quebec, Canada, 2001.

[27] M. Alizadeh and Z. H. Zhu, "A comprehensive survey of space robotic manipulators for on-orbit servicing," *Frontiers in Robotics and AI,* vol. 11, 2024.

[28] W. Whittaker, C. Urmson, P. Staritz, B. Kennedy and R. Ambrose, "ROBOTICS FOR ASSEMBLY, INSPECTION, AND MAINTENANCE OF SPACE MACROFACILITIES," in *American Institute of Aeronautics and Astronautics*, 2000.

[29] D. Li, L. Zhong, W. Zhu, Z. Xu, Q. Tang and W. Zhan, "A Survey of Space Robotic Technologies for On-Orbit Assembly," *Space: Science & Technology, Science Partnew Journal,* 2022.

[30] B. D. Iain, R. S. Buenconsejo, D. Piskorz, B. Lal, K. W. Crane and E. D. L. R. Blanco, "On-Orbit Manufacturing and Assembly of Spacecraft," *Institute for Defense Analyses, JSTOR,* 2017.

[31] A. J. Cavaciuti, J. H. Heying and J. Davis, "IN-SPACE SERVICING, ASSEMBLY, AND MANUFACTURING FOR THE NEW SPACE ECONOMY," CENTER FOR SPACE POLICY AND STRATEGY, The Aerospace Corporation, 2022.

[32] W. Doggett, "Robotic Assembly of Truss Structures for Space Systems and Future Research Plans," in *IEEE Aerospace Conference*, Big Sky, MT, USA, 2002.

[33] I. Wong, W. Chapin and E. E. Komendera, "Validation of Operations for the In-Space Assembly of a Backbone Truss for a Solar-Electric Propulsion Tug," in *2018 AIAA SPACE and Astronautics Forum and Exposition*, 2018.

[34] M. K. Mahlin, "Tall Lunar Tower Project (TLT) Robotic Tower Assembly Development," in *Lunar Surface Innovation Consortium*, 2024.

[35] R. Mukherjee and et al., "A Robotically Assembled and Serviced Science Station for Earth Observations," in *2020 IEEE Aerospace Conference*, Big Sky, MT, USA, 2020.

[36] A. Daca, D. L. d. M. Lemus, S. Backus and R. Mukherjee, "Concept and Validation of Autonomous Robotic Assembly of Antenna from ESPA Class Spacecraft," in *2024 IEEE Aerospace Conference*, Big Sky, MT, USA, 2024.

[37] M. A. Roa and et al., "PULSAR: TESTING THE TECHNOLOGIES FOR IN-ORBIT ASSEMBLY OF A LARGE TELESCOPE," 2022.

[38] "Autonomous Assembly of a Reconfigurable Space Telescope (AAReST)," Caltech, Professor Sergio Pellegrino Space Structures Labratory, 2015. [Online]. Available: https://www.pellegrino.caltech.edu/aarest-project. [Accessed 24 February 2025].

[39] M. Garcia, "Dragon Spacecraft Splashes Down Completing Resupply Mission," National Aeronautics and Space Administration (NASA), 20 April 2024. [Online]. Available: https://blogs.nasa.gov/spacestation/2024/04/30/dragon-spacecraft-splashes-down-completing-resupply-mission/. [Accessed 11 February 2025].

[40] F. e. al., "AERCam Autonomy: Intelligent Software Architecture for Robotic Free Flying Nanosatellite Inspection Vehicles," American Institute of Aeronautics and Astronautics, [Online]. Available: https://ntrs.nasa.gov/api/citations/20060046372/downloads/20060046372.pdf. [Accessed 26 07 2024].

[41] A. Ogilvie, J. Allport, M. Hannah and J. Lymer, "Autonomous Satellite Servicing Using the Orbital Express Demonstration Manipulator System," in *Proc. of the 9thInternational Symposium on Artificial Intelligence, Robotics and Automation inSpace (i-SAIRAS’08)*, 2008.

[42] A. Saplan, "Ana Saplan," 2022. [Online]. Available: https://www.darpa.mil/program/robotic-servicing-of-geosynchronous-satellites.

[43] "On-orbit Servicing, Assembly, and Manufacturing 1 (OSAM-1)," National Aeronautics and Space Administration, 22 03 2024. [Online]. Available: https://www.nasa.gov/mission/on-orbit-servicing-assembly-and-manufacturing-1/.

[44] S. Mohan, A. Saenz-Otero, S. Nolet, D. W. Miller and S. Sell, "SPHERES Flight Operations Testing and Execution," *Acta Astronautica 65,* 2009.

[45] T. Smith, J. Barlow, M. Bualat, T. Fong, C. Provencher, H. Sanchez, E. Smith and Astrobee Team, "ASTROBEE: A NEW PLATFORM FOR FREE-FLYING ROBOTICS ON THE INTERNATIONAL SPACE STATION," in *International Symposium on Artificial Intelligence, Robotics, and Automation in Space (i-SAIRAS)*, Beijing, China, 2016.

[46] J. Sullivan, E. Gambone, T. Kirven, S. Pedrotty and B. Wood, "RAPID DEVELOPMENT OF THE SEEKER FREE-FLYING INSPECTOR GUIDANCE, NAVIGATION, AND CONTROL SYSTEM," in *American Astronautical Society (AAS) Guidance and Control Conference*, 2019.

[47] "Realizing Rapid, Reduced-cost high-Risk Research (R5)," National Aeronautics and Space Administration, Ames Research Center, Moffett Field, CA, 2023.

[48] E. A. Hanlon, M. E. Lange, B. P. Keegan, J. G. Roser, D. L. Wenberg and J. S. Kang, "Design Features and Flight Results for the Autonomous Mobile On-orbit Diagnostic System (AMODS)," in *AIAA SPACE 2016*, Long Beach, California, 2016.

[49] "CONFERS Recommendations for Best Practices, Functional Requirements, and Norms for Prepared Free-Flyer Capture and Release," Consortium for Execution of Rendezvous and Servicing Operations (CONFERS), 2023.

[50] "Astrobee Guest Science Guide," National Aeronautics and Space Administration Ames Research Center, Moffet Field, CA, 2017.

[51] M. Marchesi, F. Angrilli and C. Bettanin, "On Ground Experiments of Free-flyer Space Robot Simulator in Intervention Missions," in *e 6th International Symposium on Artificial Intelligence and Robotics & Automation in Space:*, Quebec, Canada, 2001.

[52] M. Olivares-Mendez and e. al., "Zero-G Lab: A multi-purpose facility for emulating space operations," *Journal of Space Safety Engineering,* vol. 10, no. 4, pp. 509-521, 2023.

[53] H. Sai, C. Xia, . Z. Xu and H. Li, "Design and Dynamic Control: A Free-Flying Space Robot Inspired by Water Striders," *MDPI Biomimetics,* vol. 8, no. 5, 2023.

[54] S. A. A. Moosavian and E. Papadopoulos, "Free-flying robots in space: an overview of dynamics modeling, planning and control," *Robotica, Cambridge University Press,* vol. 25, pp. 537-547, 2007.

[55] B. Doerr, K. Albee, M. Ekal, R. Linares and R. Ventura, "SAFE AND UNCERTAINTY-AWARE ROBOTIC MOTION PLANNING TECHNIQUES FOR AGILE ON-ORBIT ASSEMBLY," in *Advances in the Astronautical Sciences AAS/AIAA Spaceflight Mechanics 2021*, 2021.

[56] R. H. Cannon Jr., "CONTROL OF FREE-FLYING SPACE ROBOT MANIPULATOR SYSTEMS," The Stanford University Aerospace Robotics Laboratory, Department of Aeronautics and Astronautics, Stanford, CA, 1987.

[57] S. A. A. Moosavian and R. Rastegari, "Multiple-arm space free-flying robots for manipulating objects with force tracking restrictions," *Robotics and Autonomous Systems,* vol. 56, p. 779–788, 2006.

[58] N. M. Limparis, "INERTIAL PARAMETER IDENTIFICATION OF A CAPTURED PAYLOAD ATTACHED TO A ROBOTIC MANIPULATOR ON A FREE-FLYING SPACECRAFT," University of Maryland, College Park, MD, 2024.

[59] V. Rutkovsky, V. Sukhanov and V. Glumo, "Free-Flying Manipulation Robot Using for in-Orbit Assembly of Large Space Structures," in *Proceedings of 5th International Conference on Recent Advances in Space Technologies - RAST2011*, Istanbul, Turkey, 2011.

[60] S. Yang, Y. Zhang, T. Chen, H. Wen and D. Jin, "Assembly Strategy for Modular Components Using a Dual-Arm Space Robot with Flexible Appendages," *MDPI Aerospace,* vol. 9, no. 12, 2022.

[61] D. D. L. Akin, K. M. McBryan, N. M. Limparis, C. J. Carlsen and K. P. Davis, "Miniature Orbital Dexterous Servicing System," 2014.

[62] J. Antol and D. E. Headley, "The International Space Station As a Free Flyer Servicing Node," NASA Langley Research Center, Hampton, VA, 1999.

[63] T. I. L. P. Developers, "Training with an RL Agent," NVIDIA Isaac Lab Documentation, 2026. [Online]. Available: https://isaac-sim.github.io/IsaacLab/v2.3.2/source/tutorials/03_envs/run_rl_training.html.

[64] J. Schulman, F. Wolski, P. Dhariwal, A. Radford and O. Klimov, "Proximal policy optimization algorithms," 2017.

[65] K. Stewart, S. Chapin, R. Leontie and C. G. Henshaw, "Crossing the Sim2Real Gap Between Simulation and Ground Testing to Space Deployment of Autonomous Free-flyer Control," in *International Conference on Space Robotics (iSpaRo)*, 2025.

[66] K. McBryan, R. Leontie, C. G. Henshaw, S. Chapin, B. P. Hoskins, Z. Mintz, C. Knoblauch, A. Schroer and J. Lennon, "CAMELOT: Common Architect for the Modular Evaluation of Learned Offline Trajectories," in *IROS*, 2026.

[67] "AeroCube 10A," NASA, 2022. [Online]. Available: https://nssdc.gsfc.nasa.gov/nmc/spacecraft/display.action?id=2019-022D.

[68] Kinova, [Online]. Available: https://www.kinovarobotics.com/uploads/_1000x1000_crop_center-center_none/22037/Gen3-robot-img-Cover-img-is-loaded-block-1B.webp.

[69] Canadian Space Agency , [Online]. Available: https://spaceflight101.com/iss/wp-content/uploads/sites/37/2017/10/hi-canadarm2-852-csa.jpg.